\documentclass{midl}

\usepackage{amsmath,amssymb}
\usepackage{xcolor}
\usepackage{booktabs}
\usepackage{graphicx}
\let\oldincludegraphics\includegraphics
\renewcommand{\includegraphics}[2][]{\IfFileExists{#2.pdf}{\oldincludegraphics[#1]{#2}}{\fbox{\parbox[c][2.5cm]{0.9\linewidth}{\centering\textcolor{red}{[figure #2 in preparation]}}}}}
\usepackage{tikz}
\usetikzlibrary{positioning,shadows,arrows.meta,calc,fit}

\newcommand{\res}[3]{\ifcsname res@#1@#2@#3\endcsname\csname res@#1@#2@#3\endcsname\else\textcolor{red}{[\,?\,]}\message{RES-PENDING: #1/#2/#3}\fi}
\expandafter\def\csname res@all@v5_indomain@datasets_improved\endcsname{12}% fixed
\expandafter\def\csname res@arcade@fu_original_lomo@dice\endcsname{0.255}% n=5
\expandafter\def\csname res@arcade@nnunet_lomo@dice\endcsname{0.486}% n=5
\expandafter\def\csname res@arcade@unet_lomo@dice\endcsname{0.442}% n=5
\expandafter\def\csname res@arcade@v5_lomo@dice\endcsname{0.354}% n=5
\expandafter\def\csname res@arcade@v5_lomo_preprocessing_only@dice\endcsname{0.391}% n=5
\expandafter\def\csname res@ccmseg@fu_original_lomo@dice\endcsname{0.540}% n=5
\expandafter\def\csname res@ccmseg@nnunet_lomo@dice\endcsname{0.629}% n=5
\expandafter\def\csname res@ccmseg@unet_lomo@dice\endcsname{0.712}% n=5
\expandafter\def\csname res@ccmseg@v5_lomo@dice\endcsname{0.643}% n=5
\expandafter\def\csname res@ccmseg@v5_lomo_preprocessing_only@dice\endcsname{0.638}% n=5
\expandafter\def\csname res@chase@fu_original_indomain@dice\endcsname{0.709}% n=5
\expandafter\def\csname res@chase@fu_original_lomo@dice\endcsname{0.392}% n=5
\expandafter\def\csname res@chase@identity_neither_lomo_single@dice\endcsname{0.738}% n=1
\expandafter\def\csname res@chase@nnunet_indomain@dice\endcsname{0.835}% n=5
\expandafter\def\csname res@chase@nnunet_lomo@dice\endcsname{0.620}% n=5
\expandafter\def\csname res@chase@unet_indomain@dice\endcsname{0.832}% n=5
\expandafter\def\csname res@chase@unet_lomo@dice\endcsname{0.687}% n=5
\expandafter\def\csname res@chase@v5_indomain@dice\endcsname{0.790}% n=5
\expandafter\def\csname res@chase@v5_lomo@dice\endcsname{0.709}% n=5
\expandafter\def\csname res@chase@v5_lomo_preprocessing_only@dice\endcsname{0.718}% n=5
\expandafter\def\csname res@chase@v6_indomain@dice\endcsname{0.820}% n=5
\expandafter\def\csname res@chase@v6_lomo@dice\endcsname{0.716\textsuperscript{\textcolor{red}{n=2}}}% n=2
\expandafter\def\csname res@chase@v6_lomo_oracle@dice\endcsname{0.758\textsuperscript{\textcolor{red}{n=2}}}% n=2
\expandafter\def\csname res@cornea_inhouse@fu_original_indomain@clf1\endcsname{0.691}% n=5
\expandafter\def\csname res@cornea_inhouse@fu_original_lomo@clf1\endcsname{0.409}% n=5
\expandafter\def\csname res@cornea_inhouse@nnunet_indomain@clf1\endcsname{0.739}% n=5
\expandafter\def\csname res@cornea_inhouse@nnunet_lomo@clf1\endcsname{0.584}% n=5
\expandafter\def\csname res@cornea_inhouse@unet_fewshot_k10@clf1\endcsname{0.722}% n=5
\expandafter\def\csname res@cornea_inhouse@unet_indomain@clf1\endcsname{0.740}% n=5
\expandafter\def\csname res@cornea_inhouse@unet_lomo@clf1\endcsname{0.501}% n=5
\expandafter\def\csname res@cornea_inhouse@v5_fewshot_k10@clf1\endcsname{0.669}% n=5
\expandafter\def\csname res@cornea_inhouse@v5_indomain@clf1\endcsname{0.687}% n=5
\expandafter\def\csname res@cornea_inhouse@v5_lomo@clf1\endcsname{0.447}% n=5
\expandafter\def\csname res@cornea_inhouse@v5_lomo_preprocessing_only@clf1\endcsname{0.519}% n=5
\expandafter\def\csname res@drive@fu_original_lomo@dice\endcsname{0.433}% n=5
\expandafter\def\csname res@drive@nnunet_lomo@dice\endcsname{0.667}% n=5
\expandafter\def\csname res@drive@unet_lomo@dice\endcsname{0.674}% n=5
\expandafter\def\csname res@drive@v5_lomo@dice\endcsname{0.721}% n=5
\expandafter\def\csname res@drive@v5_lomo_preprocessing_only@dice\endcsname{0.728}% n=5
\expandafter\def\csname res@drive@v6_lomo@dice\endcsname{0.716\textsuperscript{\textcolor{red}{n=2}}}% n=2
\expandafter\def\csname res@drive@v6_lomo_oracle@dice\endcsname{0.742\textsuperscript{\textcolor{red}{n=2}}}% n=2
\expandafter\def\csname res@hrf@fu_original_indomain@dice\endcsname{0.763}% n=5
\expandafter\def\csname res@hrf@fu_original_lomo@dice\endcsname{0.528}% n=5
\expandafter\def\csname res@hrf@nnunet_indomain@dice\endcsname{0.817}% n=5
\expandafter\def\csname res@hrf@nnunet_lomo@dice\endcsname{0.714}% n=5
\expandafter\def\csname res@hrf@unet_indomain@dice\endcsname{0.817}% n=5
\expandafter\def\csname res@hrf@unet_lomo@dice\endcsname{0.727}% n=5
\expandafter\def\csname res@hrf@v5_indomain@dice\endcsname{0.797}% n=5
\expandafter\def\csname res@hrf@v5_lomo@dice\endcsname{0.723}% n=5
\expandafter\def\csname res@hrf@v5_lomo_preprocessing_only@dice\endcsname{0.726}% n=5
\expandafter\def\csname res@hrf@v6_lomo@dice\endcsname{0.724\textsuperscript{\textcolor{red}{n=2}}}% n=2
\expandafter\def\csname res@hrf@v6_lomo_oracle@dice\endcsname{0.757\textsuperscript{\textcolor{red}{n=1}}}% n=1
\expandafter\def\csname res@octa500_6mm@fu_original_indomain@dice\endcsname{0.833}% n=5
\expandafter\def\csname res@octa500_6mm@fu_original_lomo@dice\endcsname{0.498}% n=5
\expandafter\def\csname res@octa500_6mm@nnunet_indomain@dice\endcsname{0.881}% n=5
\expandafter\def\csname res@octa500_6mm@nnunet_lomo@dice\endcsname{0.749}% n=5
\expandafter\def\csname res@octa500_6mm@unet_indomain@dice\endcsname{0.888}% n=5
\expandafter\def\csname res@octa500_6mm@unet_lomo@dice\endcsname{0.708}% n=5
\expandafter\def\csname res@octa500_6mm@v5_fewshot_k10@dice\endcsname{0.863}% n=5
\expandafter\def\csname res@octa500_6mm@v5_indomain@dice\endcsname{0.856}% n=5
\expandafter\def\csname res@octa500_6mm@v5_lomo@dice\endcsname{0.672}% n=5
\expandafter\def\csname res@octa500_6mm@v5_lomo_preprocessing_only@dice\endcsname{0.616}% n=5
\expandafter\def\csname res@ravir@v5_fewshot_k10@dice\endcsname{0.784}% n=5
\expandafter\def\csname res@ravir@v5_indomain@dice\endcsname{0.779}% n=5
\expandafter\def\csname res@recovery@fu_original_indomain@dice\endcsname{0.474}% n=5
\expandafter\def\csname res@recovery@fu_original_lomo@dice\endcsname{0.538}% n=5
\expandafter\def\csname res@recovery@identity_neither_lomo_single@dice\endcsname{0.641}% n=1
\expandafter\def\csname res@recovery@nnunet_indomain@dice\endcsname{0.871}% n=5
\expandafter\def\csname res@recovery@nnunet_lomo@dice\endcsname{0.688}% n=5
\expandafter\def\csname res@recovery@unet_indomain@dice\endcsname{0.854}% n=5
\expandafter\def\csname res@recovery@unet_lomo@dice\endcsname{0.647}% n=5
\expandafter\def\csname res@recovery@v5_indomain@dice\endcsname{0.784}% n=5
\expandafter\def\csname res@recovery@v5_lomo@dice\endcsname{0.601}% n=5
\expandafter\def\csname res@recovery@v5_lomo_preprocessing_only@dice\endcsname{0.602}% n=5
\expandafter\def\csname res@recovery@v6_indomain@dice\endcsname{0.831}% n=5
\expandafter\def\csname res@recovery@v6_lomo@dice\endcsname{0.641\textsuperscript{\textcolor{red}{n=1}}}% n=1
\expandafter\def\csname res@recovery@v6_lomo_oracle@dice\endcsname{0.635\textsuperscript{\textcolor{red}{n=1}}}% n=1
\expandafter\def\csname res@stare@fu_original_lomo@dice\endcsname{0.361}% n=5
\expandafter\def\csname res@stare@nnunet_lomo@dice\endcsname{0.669}% n=5
\expandafter\def\csname res@stare@unet_lomo@dice\endcsname{0.680}% n=5
\expandafter\def\csname res@stare@v5_lomo@dice\endcsname{0.679}% n=5
\expandafter\def\csname res@stare@v5_lomo_preprocessing_only@dice\endcsname{0.694}% n=5
\expandafter\def\csname res@stare@v6_lomo@dice\endcsname{0.702\textsuperscript{\textcolor{red}{n=1}}}% n=1
\expandafter\def\csname res@stare@v6_lomo_oracle@dice\endcsname{0.773\textsuperscript{\textcolor{red}{n=1}}}% n=1

\expandafter\def\csname res@chase_transfer@original@targets_above_unet\endcsname{0}
\expandafter\def\csname res@chase_transfer@original@targets_below_unet\endcsname{15}
\expandafter\def\csname res@chase_transfer@original@targets_ns\endcsname{2}
\expandafter\def\csname res@chase_transfer@original@targets_done\endcsname{17}
\expandafter\def\csname res@chase_transfer@nnunet@targets_above_unet\endcsname{11}
\expandafter\def\csname res@chase_transfer@nnunet@targets_below_unet\endcsname{5}
\expandafter\def\csname res@chase_transfer@nnunet@targets_ns\endcsname{1}
\expandafter\def\csname res@chase_transfer@nnunet@targets_done\endcsname{17}
\expandafter\def\csname res@chase_transfer@nnunetfrangi@targets_above_unet\endcsname{7}
\expandafter\def\csname res@chase_transfer@nnunetfrangi@targets_below_unet\endcsname{9}
\expandafter\def\csname res@chase_transfer@nnunetfrangi@targets_ns\endcsname{1}
\expandafter\def\csname res@chase_transfer@nnunetfrangi@targets_done\endcsname{17}
\expandafter\def\csname res@recovery_transfer@original@targets_above_unet\endcsname{1}
\expandafter\def\csname res@recovery_transfer@original@targets_below_unet\endcsname{16}
\expandafter\def\csname res@recovery_transfer@original@targets_ns\endcsname{0}
\expandafter\def\csname res@recovery_transfer@original@targets_done\endcsname{17}
\expandafter\def\csname res@recovery_transfer@nnunet@targets_above_unet\endcsname{13}
\expandafter\def\csname res@recovery_transfer@nnunet@targets_below_unet\endcsname{1}
\expandafter\def\csname res@recovery_transfer@nnunet@targets_ns\endcsname{3}
\expandafter\def\csname res@recovery_transfer@nnunet@targets_done\endcsname{17}
\expandafter\def\csname res@recovery_transfer@nnunetfrangi@targets_above_unet\endcsname{10}
\expandafter\def\csname res@recovery_transfer@nnunetfrangi@targets_below_unet\endcsname{3}
\expandafter\def\csname res@recovery_transfer@nnunetfrangi@targets_ns\endcsname{4}
\expandafter\def\csname res@recovery_transfer@nnunetfrangi@targets_done\endcsname{17}
\expandafter\def\csname res@chase_transfer@nnunetfrangi@targets_above_nnunet\endcsname{2}
\expandafter\def\csname res@chase_transfer@nnunetfrangi@targets_below_nnunet\endcsname{13}
\expandafter\def\csname res@chase_transfer@nnunetfrangi@targets_ns_nnunet\endcsname{2}
\expandafter\def\csname res@recovery_transfer@nnunetfrangi@targets_above_nnunet\endcsname{1}
\expandafter\def\csname res@recovery_transfer@nnunetfrangi@targets_below_nnunet\endcsname{15}
\expandafter\def\csname res@recovery_transfer@nnunetfrangi@targets_ns_nnunet\endcsname{1}

\jmlrvolume{-- Under Review}
\jmlryear{2027}
\jmlrworkshop{Full Paper -- MIDL 2027 submission}
\editors{Under Review for MIDL 2027}

\title[Residual Connections and Similarity Losses]{Lessons Learnt and Quantified: Residual Connections, Similarity Losses and Cross-Modality Reuse}

\midlauthor{\Name{Andreas Maier\nametag{$^{1}$}},
\Name{Sheethal Bhat\nametag{$^{1}$}},
\Name{Daniel Mosig\nametag{$^{1}$}},
\Name{Timo Tischer\nametag{$^{2}$}},
\Name{Benedikt Kleinsasser\nametag{$^{2}$}},
\Name{Martin Schicht\nametag{$^{2}$}},
\Name{Elke L{\"u}tjen-Drecoll\nametag{$^{2}$}},
\Name{Siming Bayer\nametag{$^{1}$}}\\
\addr $^{1}$ Pattern Recognition Lab, Friedrich-Alexander-Universit{\"a}t Erlangen-N{\"u}rnberg, Germany\\
\addr $^{2}$ Institute of Functional and Clinical Anatomy, Friedrich-Alexander-Universit{\"a}t Erlangen-N{\"u}rnberg, Germany\\
\addr Corresponding author: \Email{andreas.maier@fau.de}}

\begin{document}

\maketitle

\begin{abstract}
Modular networks with known operators promise reuse across imaging modalities. Fu's full method uses a U-Net-type preprocessing net followed by Frangi-Net for vessel extraction. Treating the identity as a known operator, we relate residual gradient steps and similarity-regularized image minimizers to explicit and implicit Euler updates of the same gradient flow for general differentiable downstream mappings under smoothness assumptions. We study 18 labelled datasets from eight modality groups, evaluating one-to-one transfer from CHASE\_DB1 and RECOVERY-FA19 to each source's 17 other datasets with source models and thresholds fixed. We compare Fu's original configuration, Revised Fu (residual), Revised Fu (similarity), U-Net, nnU-Net, and Fu's nnU-Net. Both revised forms use nnU-Net's training recipe. The preprocessing net preserves image characteristics while reinforcing vessels in our and nnU-Net's pipelines. The identity ablation yields close mean transfer scores for both forms, above the variant without identity, corroborating their first-order correspondence; in-domain Dice is unchanged. Qualitative evidence supports complementary, combinable routes to reuse through known-operator design and strongly augmented training. Several target references nevertheless omit or misrepresent visible anatomy. Dice penalises correct detections: RECOVERY-FA19-trained models recover omitted fine vessels and nerve branches, whereas CHASE\_DB1-trained omissions can score higher. Rankings, including nnU-Net versus Fu's nnU-Net, therefore do not fully capture anatomical recovery. Several published vessel databases require scrutiny. Code and results: \url{https://github.com/akmaier/vessel_improve}.
\end{abstract}


\section{Introduction}
\label{sec:introduction}

Modular networks with known operators promise reuse across imaging modalities. Fu's full method combines a learned preprocessing net with Frangi-Net, a differentiable multiscale vesselness operator \citep{fu2018frangi,fu2020lesson,fu2026known}; its similarity loss penalizes changes to the intermediate image.

Following the outlook of \citet{maier2022known}, we treat the identity as a known operator and an instance of \emph{network design as code}, embedded architecturally or through a similarity penalty. Differentiating the penalized image objective yields an implicit residual equation. Residual gradient steps and penalized solutions are explicit and implicit Euler updates of the same gradient flow, differing by $O(\eta^2)$ under smoothness assumptions. We establish these reparametrization and proximal interpretations for general differentiable downstream segmentation mappings.

We test whether modular reuse outperforms U-Net in the one-to-one setting of \citet{fu2020lesson}, with source-trained parameters and thresholds fixed. Across 18 labelled 2-D datasets from eight modality groups, CHASE\_DB1 and RECOVERY-FA19 models transfer unchanged to each source's 17 other datasets, within and across groups. Our revision uses nnU-Net's training recipe in two identity forms: \emph{Revised Fu (residual)} and \emph{Revised Fu (similarity)}; comparators are Fu's original configuration, U-Net, nnU-Net, and Fu's nnU-Net. The preprocessing net preserves image characteristics while reinforcing vessels across our identity configurations and nnU-Net's augmentation-heavy pipeline, supporting complementary routes to reuse. The identity ablation shows close, improved mean transfer for both forms with unchanged in-domain Dice, corroborating their first-order correspondence. We also document how incomplete or restricted target annotations penalise successful anatomical transfer.

\section{Related Work}
\label{sec:related}

Known operator learning combines prescribed computation and learned components \citep{maier2018precision,maier2022known,thies2025differentiable}; Fu's full method applies it to vessel segmentation and cross-modality reuse \citep{fu2018frangi,fu2020lesson}. Residual dynamics \citep{he2016deep,haber2018stable} and proximal algorithms \citep{parikh2014proximal} underpin our analysis.

Vessel research spans domain generalization \citep{hu2024domain,liu2025dgssa}, benchmarking \citep{fadugba2024benchmarking}, and universal models \citep{wittmann2025vesselfm,wen2025universal}. We compare source-trained modular models with U-Net \citep{ronneberger2015unet} and nnU-Net \citep{isensee2021nnunet} in direct one-to-one transfer.

\section{Method}
\label{sec:method}

\subsection{Fu's full method}
\label{sec:fu}

\begin{figure}[t]
\centering
\includegraphics[width=\linewidth,height=.40\textheight,keepaspectratio]{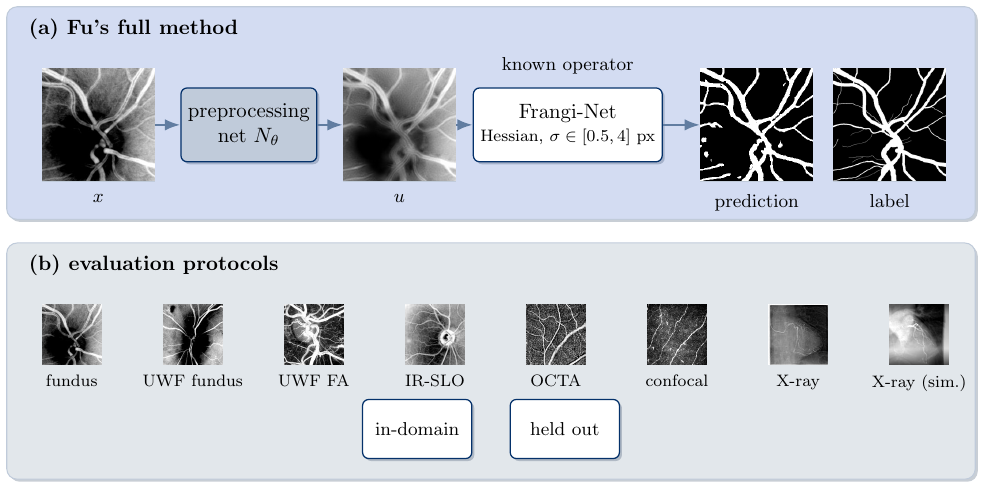}
\caption{(a) Fu's full method: input $x$, preprocessing net $N_\theta$, image $u$, and Frangi-Net (known operator; Hessian scales $\sigma\in[0.5,4]$\,px). (b) Modality groups: fundus, ultra-widefield (UWF) fundus, UWF fluorescein angiography, infrared scanning-laser ophthalmoscopy (IR-SLO), OCT angiography, corneal confocal microscopy, X-ray coronary angiography, and simulated X-ray angiography; protocols: in-domain and one-to-one transfer. The IR-SLO thumbnail is adapted from \citet{burke2024sloctolyzer}.}
\label{fig:overview}
\end{figure}

Fu's full method combines a preprocessing net $N_\theta$ with Frangi-Net \citep{fu2018frangi,fu2020lesson,fu2026known} (Figure~\ref{fig:overview}). Frangi-Net computes vesselness from multiscale Hessians,
$H_\sigma(u)=\sigma^2[\partial_{ij}(G_\sigma*u)]_{i,j=1}^{2}$,
following \citet{frangi1998multiscale}. Fu's original configuration learns the kernels; both revised forms use fixed analytic, zero-mean kernels, reflect padding, label-free contrast calibration on source training images with a positive floor, and a learned monotone head mapping vesselness to a logit. Inspection of intermediate images identified these corrections.

Common preprocessing uses single-channel $[0,1]$ images (colour fundus: green channel), a 1--99 percentile stretch within the field of view (FOV), and polarity from imaging physics (vessels bright on dark). Nearest-value filling outside the eroded FOV and loss/prediction margins suppress boundary artefacts. Source images are resampled to 3\,px vessel width; Section~\ref{sec:experiments} defines target scaling. For strongly downsampled inputs, optional \texttt{p-res} evaluates the preprocessing net and smallest filter scale at up to twice the model-grid resolution.

\subsection{The identity as a known operator}
\label{sec:identity}

For a fixed differentiable downstream segmentation mapping $S$, let
$\ell(u)=\mathcal L_{\mathrm{seg}}(S(u),y)$ and
$J_\lambda(u;x)=\ell(u)+\frac{\lambda}{2}\|u-x\|_2^2$.
The same preprocessing net $N_\theta$ gives $u=x+N_\theta(x)$ or $u=N_\theta(x)$, with losses
\begin{equation}
\begin{aligned}
L_{\mathrm{res}}(\theta)
 &=\ell(x+N_\theta(x)),\\
L_{\mathrm{sim}}(\theta)
 &=\underbrace{\ell(N_\theta(x))}_{\text{task term}}
 +\underbrace{\frac{\lambda}{2}\|N_\theta(x)-x\|_2^2}_{\text{identity term}}.
\end{aligned}
\label{eq:losses}
\end{equation}
Experiments instantiate $S$ as Frangi-Net.

\begin{proposition}[Reparametrization]
\label{prop:reparametrization}
For output coordinates $u=x+N_\theta(x)$,
\begin{equation}
J_\lambda(x+N_\theta(x);x)
=L_{\mathrm{res}}(\theta)+\frac{\lambda}{2}\|N_\theta(x)\|_2^2.
\label{eq:reparametrization}
\end{equation}
The unpenalized residual model is therefore the $\lambda=0$ case after reparametrization.
\end{proposition}
\begin{proof}
Substitute $u-x=N_\theta(x)$ into $J_\lambda$.
\end{proof}

Unrestricted direct and residual maps have equal capacity; a fixed network class $\mathcal N$ equals $\operatorname{Id}+\mathcal N$ only if closed under adding/subtracting the identity. The direct form must represent the identity to attain $u=x$; this alone does not ensure class equality.

\begin{proposition}[Residual structure from the loss derivative]
\label{prop:proximal}
Let $\ell:\mathbb R^d\to\mathbb R$ have an $L$-Lipschitz gradient. For $\lambda>L$ and $\eta=1/\lambda$, the unique minimizer of $J_\lambda$ satisfies
\begin{equation}
u^\star_\lambda
=\operatorname*{arg\,min}_u J_\lambda(u;x)
=\operatorname{prox}_{\eta\ell}(x)
=x-\eta\nabla\ell(u^\star_\lambda).
\label{eq:proximal}
\end{equation}
This implicit Euler step for $\dot u=-\nabla\ell(u)$ differs from the explicit step $u_{\mathrm{exp}}=x-\eta\nabla\ell(x)$ by $O(\eta^2)$ as $\eta\to0$.
\end{proposition}
\begin{proof}
$J_\lambda$ is $(\lambda-L)$-strongly convex and coercive. Stationarity gives Equation~\eqref{eq:proximal}. With $\delta=\|u^\star_\lambda-x\|_2$, Lipschitz continuity yields
$\delta\leq\eta\|\nabla\ell(x)\|_2+\eta L\delta$, hence
\[
\|u^\star_\lambda-u_{\mathrm{exp}}\|_2
\leq\eta L\delta
\leq\frac{\eta^2L}{1-\eta L}\|\nabla\ell(x)\|_2.
\]
\end{proof}

For convex $\ell$, the proximal characterization holds for all $\lambda>0$ \citep{parikh2014proximal}. A residual block gives the explicit step when $N_\theta(x)=-\eta\nabla\ell(x)$. Neither proposition requires Frangi-Net: classic Frangi filtering, U-Net, or a frozen foundation model may replace $S$ under the composite-loss assumptions; nonsmooth cases require separate treatment.

\begin{remark}[Initialization and finite-time training]
Initialization near $N_{\theta_0}(x)=0$ places residual outputs near $x$. Ideal image-space gradient flow at $t$ and the proximal path with $\lambda=1/t$ agree to first order but have different quadratic spectral filters \citep{ali2019continuous}.
\end{remark}

\begin{figure}[t]
\centering
\includegraphics[width=\linewidth,height=.36\textheight,keepaspectratio]{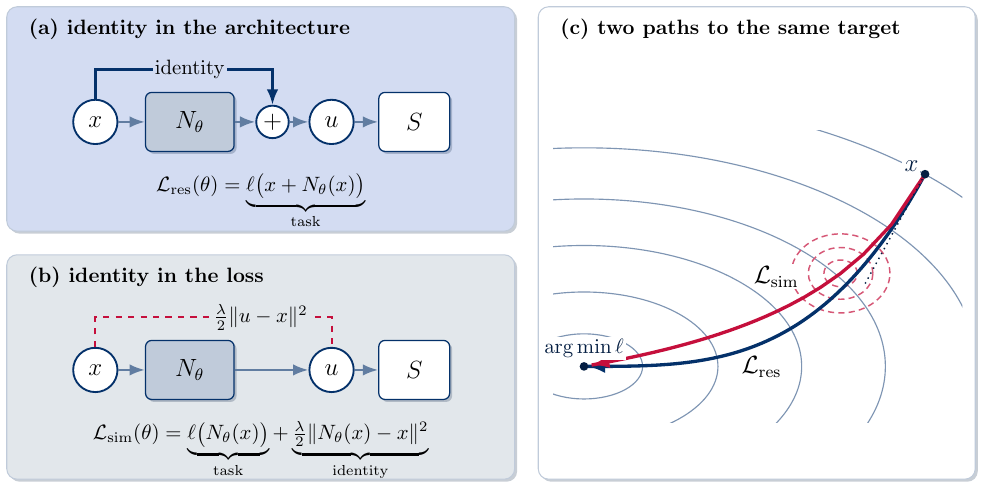}
\caption{Identity in architecture and objective.
(a) $u=x+N_\theta(x)$ with $L_{\mathrm{res}}(\theta)=\ell(x+N_\theta(x))$.
(b) $u=N_\theta(x)$ with $L_{\mathrm{sim}}(\theta)=\ell(N_\theta(x))+\frac{\lambda}{2}\|N_\theta(x)-x\|_2^2$ (task and identity terms), where $\ell(u)=\mathcal L_{\mathrm{seg}}(S(u),y)$.
(c) For a strictly convex quadratic loss, image-space paths of $u$ from $x$: blue ($L_{\mathrm{res}}$), ideal gradient flow; red ($L_{\mathrm{sim}}$), per-image minimizers. Start, initial direction $-\nabla\ell(x)$, and limiting target $\arg\min\ell$ coincide, but intermediate paths generally differ.}
\label{fig:identity_ops}
\end{figure}

Figure~\ref{fig:identity_ops} depicts both identity formulations. Maximum-error and expected-error bounds concern exactly embedded known operators \citep{maier2019learning,maier2026deep}; soft penalties or unrestricted residual pathways need not inherit tighter bounds.

\subsection{Training configurations}
\label{sec:configurations}

Fu's original configuration follows the publication. Both revised forms use a preprocessing net with 32 base channels and four levels: $(u,\lambda_s)=(x+N_\theta(x),0)$ for Revised Fu (residual), and $(N_\theta(x),0.1)$ for Revised Fu (similarity), with $\lambda_s=\lambda$ in Equation~\eqref{eq:losses}. Training uses Adam with $168\times168$ patches, batch $50$, $12{,}000$ steps, and polynomial decay (exponent $0.9$) from a base learning rate of $5\times10^{-5}$ ($20\times$ for the preprocessing net). Augmentation comprises arbitrary rotations, scaling ($0.7$--$1.4$), mirroring, Gaussian noise, blur, brightness, contrast, low resolution, gamma and inverted gamma. Fu's vessel-width-weighted focal loss uses $\alpha=0.9$, $\gamma=2$, and vessel-pixel weight $w(d)=\min\{5,\max[1,(0.18d)^{-1}]\}$ for local vessel diameter $d$ \citep{fu2020lesson}. Final weights are evaluated without early stopping; inference averages four mirror configurations.

Frangi-Net uses Fu's fixed, zero-mean Hessian kernels, $c$ calibrated on training images, a monotone head and reflective padding. For strongly downsampled sources, the preprocessing net runs at up to $2\times$ resolution. The similarity loss includes pixels outside the FOV with weight $1$. The ablation adds $u=N_\theta(x)$, $\lambda_s=0$ (without identity), keeping other settings fixed. U-Net uses our common pipeline; nnU-Net uses ResEnc M, 2-D, its own pipeline, and 250 epochs \citep{isensee2024revisited}. Fu's nnU-Net applies Fu's design within nnU-Net's pipeline (Section~\ref{sec:experiments}).

\section{Experimental Setup}
\label{sec:experiments}

\paragraph{Datasets and splits.}
We study 18 labelled 2-D datasets in eight modality groups: seven imaging modalities and simulated X-ray angiography (Figure~\ref{fig:overview}). CHASE\_DB1 \citep{fraz2012ensemble} and RECOVERY-FA19 \citep{ding2020novel} are sources because all six methods, including Fu's nnU-Net, have complete five-round in-domain results. Targets include OCTA-500 (6\,mm) \citep{li2024octa500}, ARCADE \citep{popov2024arcade}, CCM-Seg \citep{qiao2026annotated}, in-house corneal confocal images with sub-basal nerve centerline annotations, and simulated X-ray angiograms rendered from ImageCAS CT volumes \citep{zeng2023imagecas}. The responsible ethics committee approved use of the in-house corneal confocal data; its name and approval number will be given in the final version.

Released test sets are retained with five seeds; otherwise, five-fold cross-validation groups subjects or patients where applicable. A round denotes a seed or fold.

\paragraph{One-to-one transfer.}
Models trained in-domain on one source transfer unchanged to the other 17 datasets ($2\times17=34$ transfers per method), pairing source round $k$ with target round-$k$ test splits. Parameters, including Frangi-Net calibration, and source validation-optimal thresholds remain fixed. Target annotations serve only evaluation.

\paragraph{Label-free target scale matching.}
The source median vessel width $w_s$ is computed from $2D-1$ on the reference skeleton ($D$: distance transform). Source and target ridge scales $\sigma_s^\star$ and $\sigma_t^\star$ maximise the $\gamma$-normalized Hessian ridge response \citep{lindeberg1998edge}. Source quantities use source training images; target scale selection uses unlabeled images. Expressing source width and ridge scale in the same native pixel coordinates, define
\begin{equation}
\rho_s=\frac{w_s}{\sigma_s^\star},
\qquad
\widehat w_{t\mid s}=\rho_s\sigma_t^\star,
\qquad
a_{s\to t}=\frac{w_s^{\mathrm{model}}}{\widehat w_{t\mid s}},
\label{eq:scale_matching}
\end{equation}
where $w_s^{\mathrm{model}}$ is the source model's input-grid vessel width. Resizing targets by $a_{s\to t}$ matches their estimated width to the source training scale without target labels; the common pipeline uses $w_s^{\mathrm{model}}=3$\,px.

\paragraph{Fu's nnU-Net baseline.}
Fu's nnU-Net retains the design and Frangi-Net settings but uses nnU-Net v2's self-configured pipeline with a residual-encoder U-Net M preprocessing net \citep{isensee2021nnunet,isensee2024revisited}. Native-grid inputs are z-scored; Frangi-Net scales are rescaled accordingly. The preprocessing net has one output channel and a zero-initialised last layer, with $u=x+N_\theta(x)$. Training uses $512\times512$ patches, batch $13$, Nesterov SGD (momentum $0.99$), initial learning rate $10^{-2}$ with polynomial decay, $250$ epochs of $250$ iterations, Dice plus cross-entropy loss, and default nnU-Net augmentation. Inference uses sliding windows and mirroring. Deep supervision is omitted because Frangi-Net lacks lower-resolution outputs; plain nnU-Net retains it. Frangi-Net runs in \texttt{fp32} outside mixed precision with numerically equivalent separable kernels. No similarity loss is used. The five rounds, thresholds and transfer protocol are unchanged; nnU-Net comparisons concern pipelines as well as architectures.

\paragraph{Metrics.}
Primary metrics inside the FOV are Dice, or centerline F1 (clF1; two-pixel tolerance) for in-house cornea. Tables give mean $\pm$ SD over five rounds. Transfer summaries in Tables~\ref{tab:transfer_chase}, \ref{tab:transfer_recovery}, and~\ref{tab:ablation} average primary metrics over the 17 targets within each round, then report mean $\pm$ SD over rounds. In-domain evaluations use $n=28$ for CHASE\_DB1 and $n=8$ for RECOVERY-FA19.

\section{Results}
\label{sec:results}

\paragraph{In-domain and one-to-one transfer.}
Revised Fu (residual) and Revised Fu (similarity) yield similar in-domain Dice (Table~\ref{tab:indomain}): $0.821\pm0.008$ and $0.820\pm0.009$ on CHASE\_DB1, and $0.831\pm0.018$ and $0.829\pm0.017$ on RECOVERY-FA19, respectively. U-Net and nnU-Net remain ahead in-domain on both sources. Tables~\ref{tab:transfer_chase} and~\ref{tab:transfer_recovery} report one-to-one transfer to each of the 17 targets and, in the last row, the mean across targets.

\begin{table}[t]
\centering
\caption{In-domain Dice for six methods on CHASE\_DB1 and RECOVERY-FA19: mean $\pm$ SD over five rounds.}
\label{tab:indomain}
\small
\resizebox{\linewidth}{!}{% generated by make_tables.py; do not edit
\begin{tabular}{lcccccc}
\toprule
Dataset & Fu's original & Revised Fu (residual) & Revised Fu (similarity) & U-Net & nnU-Net & Fu's nnU-Net \\
\midrule
CHASE\_DB1 & $0.709\pm0.025$ & $0.821\pm0.008$ & $0.820\pm0.009$ & $0.832\pm0.011$ & $0.835\pm0.009$ & $0.833\pm0.010$ \\
RECOVERY-FA19 & $0.474\pm0.110$ & $0.831\pm0.018$ & $0.829\pm0.017$ & $0.854\pm0.017$ & $0.871\pm0.020$ & $0.868\pm0.019$ \\
\bottomrule
\end{tabular}
}
\end{table}

\begin{table}[t]
\centering
\caption{CHASE\_DB1 transfer to 17 targets: mean $\pm$ SD over five rounds (Dice; clF1 for in-house cornea). Last row: mean over 17 targets (mean $\pm$ SD over rounds).}
\label{tab:transfer_chase}
\small
\resizebox{\linewidth}{!}{% generated by make_tables.py; do not edit
\begin{tabular}{llcccccc}
\toprule
Group & Target & Fu's original & Revised Fu (residual) & Revised Fu (similarity) & U-Net & nnU-Net & Fu's nnU-Net \\
\midrule
Corneal confocal & Cornea (in-house)$^\dagger$ & $0.345\pm0.035$ & $0.589\pm0.036$ & $0.591\pm0.029$ & $0.507\pm0.055$ & $0.560\pm0.050$ & $0.447\pm0.068$ \\
 & CCM-Seg & $0.455\pm0.102$ & $0.678\pm0.017$ & $0.674\pm0.011$ & $0.552\pm0.022$ & $0.674\pm0.030$ & $0.614\pm0.056$ \\
Fundus & DRIVE & $0.640\pm0.041$ & $0.730\pm0.024$ & $0.730\pm0.022$ & $0.678\pm0.038$ & $0.752\pm0.041$ & $0.761\pm0.028$ \\
 & HRF & $0.661\pm0.056$ & $0.795\pm0.014$ & $0.793\pm0.014$ & $0.799\pm0.012$ & $0.793\pm0.011$ & $0.782\pm0.015$ \\
 & STARE & $0.534\pm0.053$ & $0.671\pm0.031$ & $0.647\pm0.034$ & $0.630\pm0.082$ & $0.750\pm0.031$ & $0.730\pm0.019$ \\
OCTA & OCTA-500 (6\,mm) & $0.391\pm0.062$ & $0.722\pm0.016$ & $0.737\pm0.028$ & $0.619\pm0.072$ & $0.682\pm0.081$ & $0.553\pm0.113$ \\
 & OCTA-500 (3\,mm) & $0.276\pm0.053$ & $0.556\pm0.048$ & $0.571\pm0.063$ & $0.474\pm0.101$ & $0.592\pm0.114$ & $0.406\pm0.117$ \\
 & ROSSA & $0.454\pm0.060$ & $0.786\pm0.018$ & $0.785\pm0.018$ & $0.689\pm0.071$ & $0.749\pm0.066$ & $0.641\pm0.108$ \\
 & Giarratano & $0.701\pm0.085$ & $0.643\pm0.124$ & $0.674\pm0.093$ & $0.674\pm0.117$ & $0.566\pm0.136$ & $0.701\pm0.081$ \\
 & ROSE-1 & $0.335\pm0.030$ & $0.433\pm0.016$ & $0.440\pm0.011$ & $0.398\pm0.009$ & $0.439\pm0.016$ & $0.422\pm0.025$ \\
 & ROSE-2 & $0.214\pm0.008$ & $0.277\pm0.009$ & $0.268\pm0.007$ & $0.272\pm0.017$ & $0.256\pm0.015$ & $0.250\pm0.019$ \\
UWF FA & RECOVERY-FA19 & $0.514\pm0.018$ & $0.528\pm0.129$ & $0.605\pm0.062$ & $0.522\pm0.070$ & $0.688\pm0.052$ & $0.713\pm0.042$ \\
UWF fundus & PRIME-FP20 & $0.239\pm0.024$ & $0.431\pm0.045$ & $0.418\pm0.060$ & $0.483\pm0.072$ & $0.417\pm0.072$ & $0.403\pm0.077$ \\
IR-SLO & RAVIR & $0.563\pm0.087$ & $0.750\pm0.041$ & $0.748\pm0.044$ & $0.674\pm0.046$ & $0.758\pm0.040$ & $0.752\pm0.026$ \\
X-ray angiography & ARCADE & $0.265\pm0.023$ & $0.379\pm0.011$ & $0.367\pm0.008$ & $0.366\pm0.008$ & $0.373\pm0.019$ & $0.350\pm0.015$ \\
 & DCA1 & $0.449\pm0.067$ & $0.670\pm0.022$ & $0.639\pm0.023$ & $0.630\pm0.048$ & $0.692\pm0.052$ & $0.642\pm0.047$ \\
X-ray (simulated) & ImageCAS (DRR) & $0.363\pm0.110$ & $0.450\pm0.021$ & $0.470\pm0.014$ & $0.466\pm0.055$ & $0.390\pm0.023$ & $0.379\pm0.023$ \\
\midrule
\multicolumn{2}{l}{Mean over 17 targets} & $0.435\pm0.040$ & $0.593\pm0.012$ & $0.598\pm0.013$ & $0.555\pm0.009$ & $0.596\pm0.014$ & $0.562\pm0.024$ \\
\bottomrule
\end{tabular}
}
\end{table}

\begin{table}[t]
\centering
\caption{RECOVERY-FA19 transfer to 17 targets: mean $\pm$ SD over five rounds (Dice; clF1 for in-house cornea). Last row: mean over 17 targets (mean $\pm$ SD over rounds).}
\label{tab:transfer_recovery}
\small
\resizebox{\linewidth}{!}{% generated by make_tables.py; do not edit
\begin{tabular}{llcccccc}
\toprule
Group & Target & Fu's original & Revised Fu (residual) & Revised Fu (similarity) & U-Net & nnU-Net & Fu's nnU-Net \\
\midrule
Corneal confocal & Cornea (in-house)$^\dagger$ & $0.282\pm0.080$ & $0.397\pm0.062$ & $0.394\pm0.063$ & $0.401\pm0.053$ & $0.438\pm0.050$ & $0.417\pm0.060$ \\
 & CCM-Seg & $0.355\pm0.133$ & $0.495\pm0.084$ & $0.496\pm0.072$ & $0.428\pm0.061$ & $0.625\pm0.043$ & $0.590\pm0.059$ \\
Fundus & CHASE\_DB1 & $0.306\pm0.123$ & $0.644\pm0.086$ & $0.669\pm0.049$ & $0.477\pm0.137$ & $0.718\pm0.019$ & $0.706\pm0.020$ \\
 & DRIVE & $0.413\pm0.168$ & $0.710\pm0.022$ & $0.715\pm0.024$ & $0.558\pm0.076$ & $0.725\pm0.013$ & $0.711\pm0.020$ \\
 & HRF & $0.382\pm0.180$ & $0.625\pm0.055$ & $0.641\pm0.052$ & $0.590\pm0.103$ & $0.688\pm0.051$ & $0.691\pm0.047$ \\
 & STARE & $0.326\pm0.106$ & $0.564\pm0.047$ & $0.583\pm0.051$ & $0.455\pm0.060$ & $0.646\pm0.044$ & $0.637\pm0.035$ \\
OCTA & OCTA-500 (6\,mm) & $0.320\pm0.119$ & $0.472\pm0.017$ & $0.464\pm0.063$ & $0.557\pm0.073$ & $0.542\pm0.133$ & $0.512\pm0.133$ \\
 & OCTA-500 (3\,mm) & $0.239\pm0.100$ & $0.355\pm0.015$ & $0.353\pm0.051$ & $0.448\pm0.080$ & $0.446\pm0.176$ & $0.421\pm0.162$ \\
 & ROSSA & $0.359\pm0.142$ & $0.547\pm0.029$ & $0.521\pm0.057$ & $0.583\pm0.058$ & $0.590\pm0.108$ & $0.567\pm0.105$ \\
 & Giarratano & $0.707\pm0.089$ & $0.761\pm0.023$ & $0.754\pm0.037$ & $0.632\pm0.100$ & $0.641\pm0.225$ & $0.609\pm0.229$ \\
 & ROSE-1 & $0.314\pm0.055$ & $0.359\pm0.011$ & $0.371\pm0.018$ & $0.342\pm0.022$ & $0.388\pm0.012$ & $0.383\pm0.014$ \\
 & ROSE-2 & $0.185\pm0.039$ & $0.234\pm0.011$ & $0.233\pm0.012$ & $0.235\pm0.008$ & $0.245\pm0.016$ & $0.240\pm0.015$ \\
UWF fundus & PRIME-FP20 & $0.108\pm0.050$ & $0.291\pm0.072$ & $0.318\pm0.057$ & $0.211\pm0.068$ & $0.466\pm0.040$ & $0.448\pm0.038$ \\
IR-SLO & RAVIR & $0.362\pm0.129$ & $0.672\pm0.039$ & $0.669\pm0.043$ & $0.637\pm0.072$ & $0.747\pm0.035$ & $0.738\pm0.044$ \\
X-ray angiography & ARCADE & $0.134\pm0.065$ & $0.275\pm0.016$ & $0.285\pm0.019$ & $0.302\pm0.068$ & $0.334\pm0.023$ & $0.313\pm0.030$ \\
 & DCA1 & $0.259\pm0.092$ & $0.460\pm0.032$ & $0.483\pm0.030$ & $0.489\pm0.097$ & $0.608\pm0.025$ & $0.574\pm0.027$ \\
X-ray (simulated) & ImageCAS (DRR) & $0.085\pm0.037$ & $0.320\pm0.093$ & $0.350\pm0.047$ & $0.244\pm0.108$ & $0.409\pm0.088$ & $0.402\pm0.067$ \\
\midrule
\multicolumn{2}{l}{Mean over 17 targets} & $0.302\pm0.086$ & $0.481\pm0.027$ & $0.488\pm0.027$ & $0.446\pm0.046$ & $0.544\pm0.024$ & $0.527\pm0.023$ \\
\bottomrule
\end{tabular}
}
\end{table}

\paragraph{Identity ablations.}
Under the same training recipe, the variant without identity yields in-domain Dice of $0.820\pm0.009$ on CHASE\_DB1 and $0.831\pm0.016$ on RECOVERY-FA19, close to both identity forms (Table~\ref{tab:ablation}). In the order without identity, residual connection, and similarity loss, mean transfer scores over 17 targets are $0.590\pm0.012$, $0.593\pm0.012$, and $0.598\pm0.013$ from CHASE\_DB1, and $0.474\pm0.043$, $0.481\pm0.027$, and $0.488\pm0.027$ from RECOVERY-FA19. Both identity forms improve mean transfer and remain close, corroborating the mathematical interpretation; in-domain Dice is unchanged.

\begin{table}[t]
\centering
\caption{Identity ablation under the same training recipe: without identity, residual connection, and similarity loss. Mean $\pm$ SD over five rounds for in-domain Dice and the mean primary score across 17 transfer targets per source.}
\label{tab:ablation}
\small
\resizebox{\linewidth}{!}{% generated by make_tables.py; do not edit
\begin{tabular}{lccc}
\toprule
& without identity & residual & similarity \\
\midrule
CHASE\_DB1 in-domain & $0.820\pm0.009$ & $0.821\pm0.008$ & $0.820\pm0.009$ \\
CHASE\_DB1 $\to$ 17 targets & $0.590\pm0.012$ & $0.593\pm0.012$ & $0.598\pm0.013$ \\
RECOVERY-FA19 in-domain & $0.831\pm0.016$ & $0.831\pm0.018$ & $0.829\pm0.017$ \\
RECOVERY-FA19 $\to$ 17 targets & $0.474\pm0.043$ & $0.481\pm0.027$ & $0.488\pm0.027$ \\
\bottomrule
\end{tabular}
}
\end{table}

\begin{figure}[t]
\centering
\includegraphics[width=\linewidth]{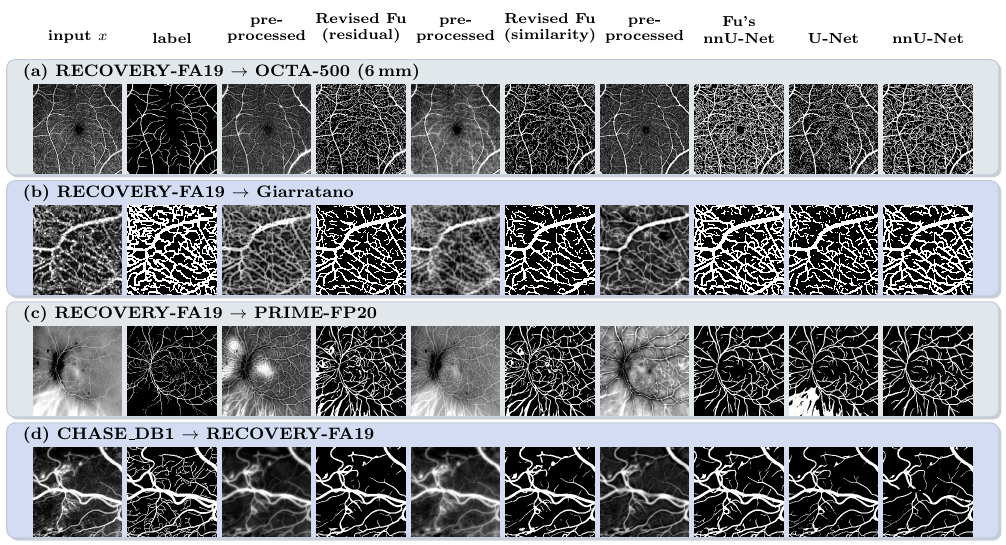}
\caption{Native-resolution centre crops (round~0, first test image): (a)--(c) RECOVERY-FA19 to OCTA-500 (6\,mm), Giarratano, and PRIME-FP20; (d) CHASE\_DB1 to RECOVERY-FA19. Columns: input $x$, label; preprocessed image $u$ then thresholded detection for Revised Fu (residual), Revised Fu (similarity), and Fu's nnU-Net; U-Net and nnU-Net detections, all at source-validation thresholds. Ground-truth defects hamper quantitative evaluation: Giarratano's inaccurate $91\times91$ masks and fine structures visible in the input but missing from labels.}
\label{fig:qualitative}
\end{figure}

\paragraph{What Dice does not show.}
Ground-truth defects hamper quantitative evaluation: correct detections of visible, unlabelled anatomy count as false positives. RECOVERY-FA19-trained models recover capillaries deliberately excluded by OCTA-500's \texttt{GT\_LargeVessel} masks \citep{li2024octa500} and thin nerve branches frequently omitted by CCM-Seg \citep{qiao2026annotated} (Figures~\ref{fig:qualitative} and~\ref{fig:app_recovery}). Giarratano's blocky $91\times91$ masks misrepresent visible vessels. CHASE\_DB1's first-observer labels largely omit the finest vessels \citep{fraz2012ensemble}; models trained on them miss fine vessels labelled in RECOVERY-FA19 but can better match restricted target masks. Revised Fu (similarity) obtains $0.737\pm0.028$ Dice on OCTA-500 (6\,mm) from CHASE\_DB1 versus $0.464\pm0.063$ from RECOVERY-FA19, although the latter recovers more visible fine structures. Dice against released masks cannot resolve their defects or fully capture anatomical transfer. Some transfers also generate plausible-looking vessel structures in the preprocessing net's output that need not be anatomically correct (Figures~\ref{fig:app_chase} and~\ref{fig:app_recovery}). Distinguishing missing annotations from plausible but incorrect structures requires better ground truth. X-ray angiography (ARCADE, ImageCAS) exceeds these models' transfer capacity (Appendix~\ref{app:qualitative_transfer}).

\section{Discussion and Conclusion}
\label{sec:discussion}

Known-operator design supports modular reuse through a preprocessing net and Frangi-Net. The identity's architectural and objective-based formulations instantiate network design as code \citep{maier2022known}; their residual/proximal interpretation relates the corresponding image-space updates.

Revised Fu (residual), Revised Fu (similarity), and Fu's nnU-Net show the intended intermediate representation: the preprocessing net preserves image characteristics while reinforcing vessels. The latter's qualitative results support the compatibility and benefit of combining known-operator design with nnU-Net's augmentation-heavy pipeline.

The identity ablation holds the preprocessing net and training recipe fixed. Residual and similarity forms give close mean transfer scores, both above the variant without identity, while in-domain Dice is unchanged. This closeness empirically corroborates our mathematical interpretation: residual gradient and similarity-regularized proximal steps are explicit and implicit Euler updates of the same gradient flow, agreeing to first order.

Annotation quality nevertheless limits quantitative interpretation. Inspected public crops show RECOVERY-FA19-trained models recovering omitted fine vessels and nerve branches, while CHASE\_DB1-trained omissions can improve agreement with large-vessel masks. OCTA-500 and ARCADE deliberately restrict annotation scope; others omit fine structures or represent anatomy coarsely. Source comparisons and Fu's nnU-Net versus nnU-Net therefore require images and annotation protocols: lower Dice alone does not establish worse anatomical transfer.

The X-ray domain shift (ARCADE, ImageCAS) exceeds what these models handle, as shown by ImageCAS border and background false positives (Appendix~\ref{app:qualitative_transfer}). Some transfers also produce plausible-looking structures whose correctness cannot be inferred from appearance alone (Figures~\ref{fig:app_chase} and~\ref{fig:app_recovery}). These observations reinforce the need to scrutinize published vessel databases.

Our experiments support modular reuse, while showing why neither Dice against incomplete references nor visual plausibility alone establishes anatomical accuracy. More complete, accurate ground truth is needed to distinguish recovered fine anatomy from potentially spurious vessel structures.

\bibliography{refs}

\clearpage
\appendix
\section{Qualitative transfer to all public targets}
\label{app:qualitative_transfer}

\setcounter{figure}{0}
\renewcommand{\thefigure}{A\arabic{figure}}
\ifdefined\theHfigure
  \renewcommand{\theHfigure}{appendix.\arabic{figure}}
\fi

\begin{figure}[p]
\centering
\includegraphics[width=\linewidth]{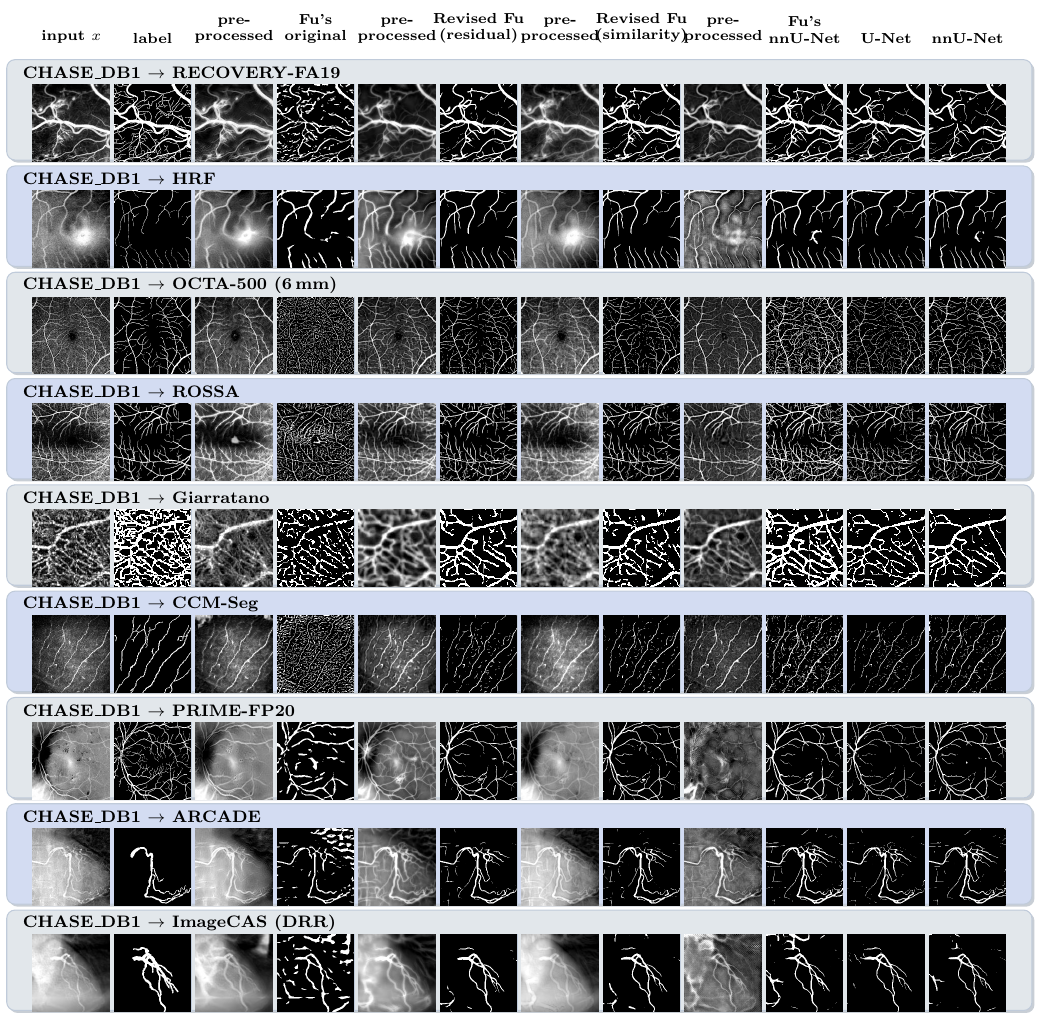}
\caption{CHASE\_DB1 transfer to all public targets; preprocessed images $u$ precede detections.}
\label{fig:app_chase}
\end{figure}

\begin{figure}[p]
\centering
\includegraphics[width=\linewidth]{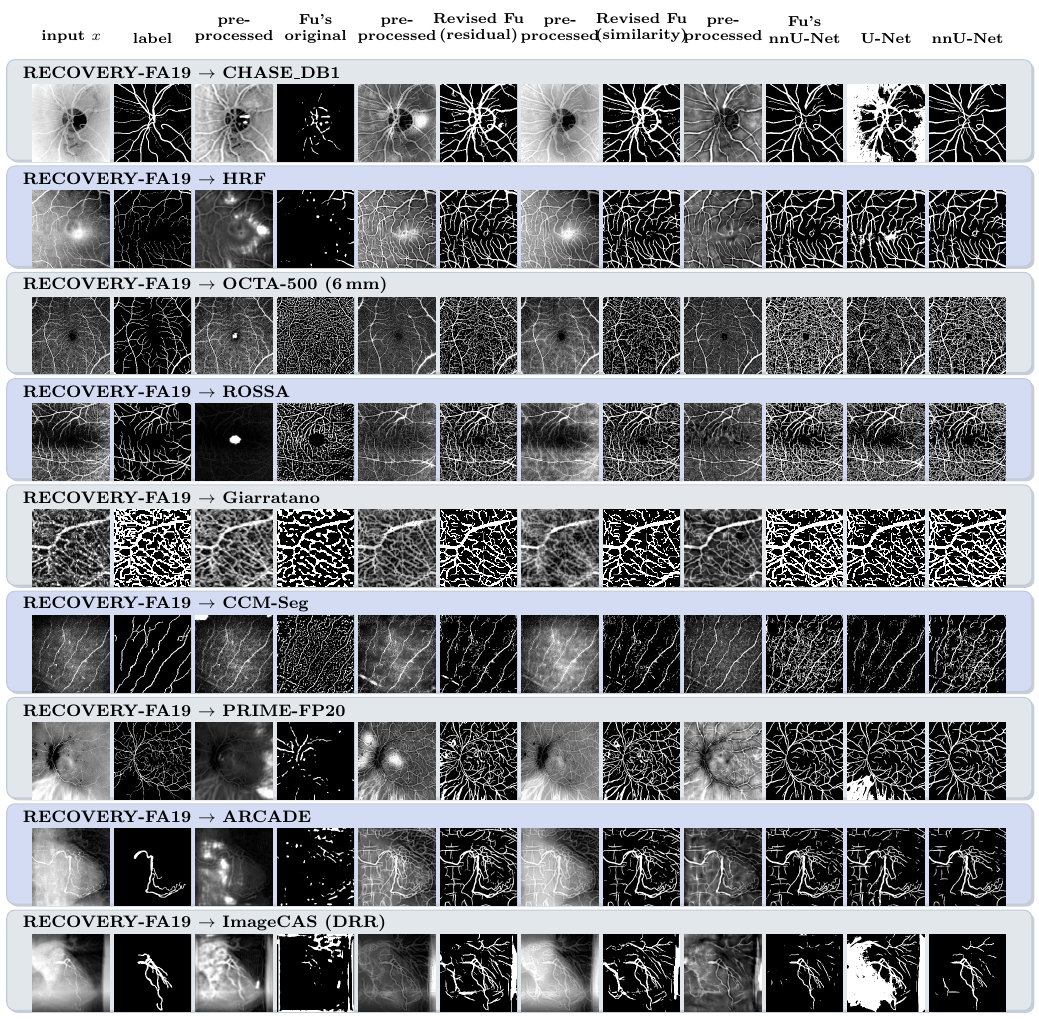}
\caption{RECOVERY-FA19 transfer to all public targets; column order matches Figure~\ref{fig:app_chase}.}
\label{fig:app_recovery}
\end{figure}

\begin{figure}[p]
\centering
\includegraphics[width=\linewidth]{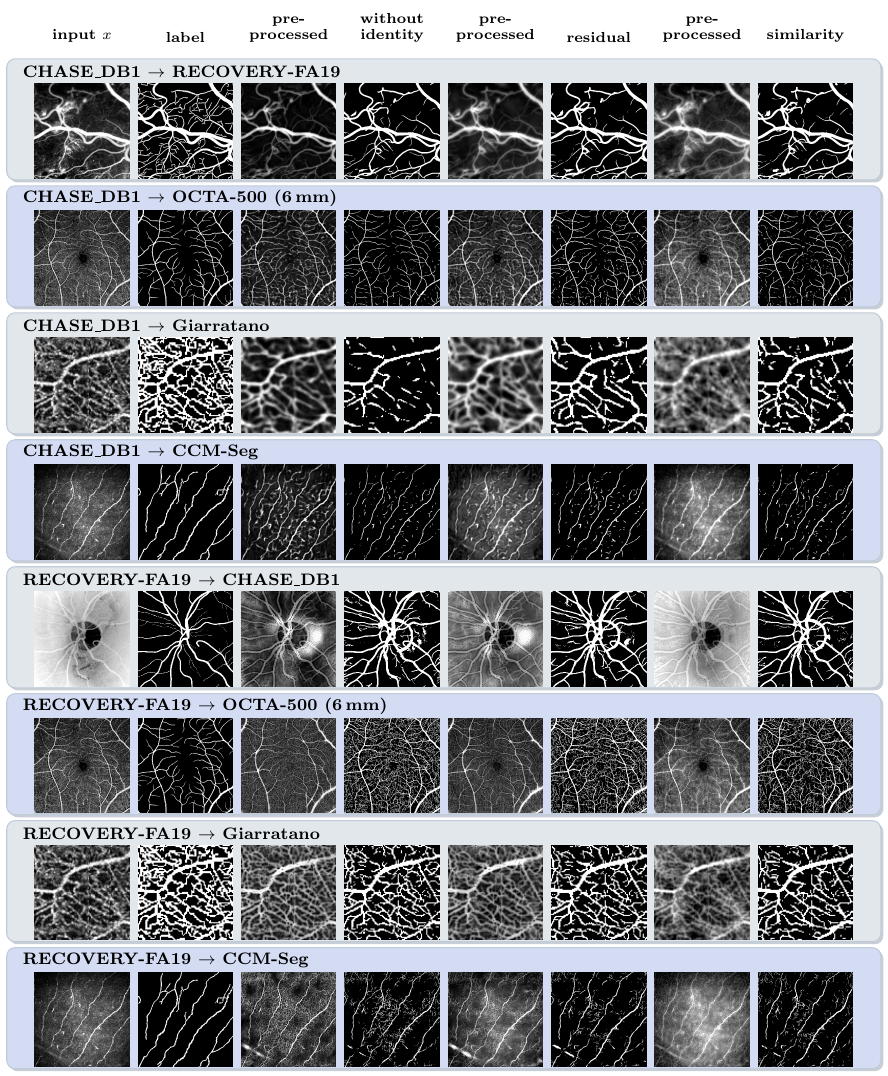}
\caption{Identity ablation: without identity, residual, and similarity; $u$ then detection across 8 source--target pairs.}
\label{fig:app_variants}
\end{figure}

Figures~\ref{fig:app_chase} and~\ref{fig:app_recovery} show all public targets; columns are input, label; preprocessed image $u$ then detection for Fu's original configuration, Revised Fu (residual), Revised Fu (similarity), and Fu's nnU-Net; U-Net and nnU-Net detections last.
Figure~\ref{fig:app_variants} compares preprocessed images $u$ followed by detections for the without-identity, residual, and similarity ablation variants across 8 source--target pairs.
These models cannot handle the shift to X-ray angiography (ARCADE, ImageCAS), producing border/background false positives; references cover only SYNTAX segments or a projected CT tree.

\end{document}